\pdfoutput=1
\documentclass[table]{gtech}

\ifPDFTeX
  \usepackage{tgpagella}
  \usepackage{mathpazo}
\else
  \usepackage{unicode-math}
\fi
\usepackage{inconsolata}

\usepackage{amsmath}
\usepackage{amssymb}
\usepackage{amsthm}
\usepackage{algorithm}
\usepackage{algpseudocode}
\usepackage{enumitem}
\usepackage{titletoc}
\usepackage{xspace}
\newcommand{\mixmerge}{\textup{\textsc{Mix Merge}}\xspace}
\theoremstyle{plain}

\newtheorem{proposition}{Proposition}[section]
\Crefname{proposition}{Proposition}{Propositions}

\theoremstyle{definition}

\theoremstyle{remark}
\newtheorem*{remark}{Remark}

\graphicspath{{figures/}{assets/}}
\gtechlogostrue

\title{Mix Merge: Improving LLM Pre-Training by Merging Across Data Mixtures}
\author[1,2,\star,\dagger]{Bing Liu}
\author[1,\star]{Zihang Zeng}
\author[1,3,\dagger]{Zhehao Huang}
\author[2]{Limin Lu}
\author[1,\dagger]{Xiaowen Jiang}
\author[1]{Kunlong Chen}
\author[1]{Jia Liu}
\author[1,\ddagger]{Zhiqiang Zhang}
\author[2,\ddagger]{Chengcheng Zhao}
\affiliation[1]{Ling Team, Ant Group}
\affiliation[2]{Zhejiang University}
\affiliation[3]{Shanghai Jiao Tong University}
\contribution[\star]{Equal contribution}
\contribution[\dagger]{Contribution during internship at Ant Group}
\contribution[\ddagger]{Corresponding authors}
\date{\today}
\DeclareRobustCommand{\corremails}{\email{lingyao.zzq@antgroup.com}, \email{chengchengzhao@zju.edu.cn}}
\gtechdata[Correspondence]{\corremails}

\abstract{In large language model (LLM) pre-training, model merging offers a horizon-free alternative to learning-rate decay without fixing the training length in advance, with most existing studies focusing on merging checkpoints trained on the same dataset. 
In practice, however, large-scale pre-training often trains multiple late-stage runs from a shared checkpoint with \emph{slightly different data mixtures}, and typically \textbf{only the best-performing run} is selected while the remaining ones are discarded.
In this paper, we show that these runs need not be discarded: merging checkpoints across nearby data mixtures gives a stronger base model.
We call this method \mixmerge, a simple weight-averaging strategy that combines periodic checkpoints across runs with no extra training cost.
On Ling-3.0-flash, a 124B Mixture-of-Experts (MoE) model, this approach beats single-run averaging even under the \emph{same total training tokens} and improves further when combining complete runs; comparison with Ling-3.0-tiny (7.9B MoE) shows that these gains are much stronger at larger scale.
Finally, we give a theoretical explanation of this gain from a local convex-optimization perspective.}

\begin{document}
\maketitle

\section{Introduction}
\label{sec:intro}

Model merging combines the parameters of multiple models into one, improving performance without extra training or inference cost \citep{wortsman2022soups}.
Most prior studies apply it in large language model (LLM) \emph{post-training} to combine models fine-tuned on different tasks or domains \citep{ilharco2023editing,yadav2023tiesmerging,yu2024language,huang2026rainmerging}.
In \emph{pre-training}, by contrast, model merging is motivated by Polyak-Ruppert iterate averaging in convex optimization \citep{ruppert1988efficient,polyak1992acceleration}.
Along a single training run, averaging checkpoints reduces optimization noise \citep{izmailov2018swa,sanyal2023early,zhou2026extra} and matches the performance of learning-rate decay without fixing the training length in advance \citep{li2025model,tian2025wsm,meterez2026anytime}, enabling ``horizon-free'' pre-training.
Recent work also averages checkpoints across multiple runs, mostly under the same data recipe (varying data order or optimization settings) \citep{olmo2025olmo2,huang2026trajectory}.

In industrial-scale LLM pre-training, however, data recipes rarely stay fixed across runs.
Modern models are usually trained in multiple stages \citep{yang2025qwen3,team2025every,olmo2025olmo3,glm5team2026glm5}, following an initial general stage with later pre-training stages (often called mid-training or annealing) to extend context length and improve math, coding, and reasoning.
Because this final stage strongly affects model quality \citep{hu2024minicpm,liu2025midtraining}, it is common to train several runs with slightly different data recipes from the same checkpoint \citep{blakeney2024spark,olmo2025olmo2} and keep only the best one.
Yet instead of discarding the rest, a natural idea is to merge them to see whether we can get a stronger base model. While \citet{liu2026instellamoe} report that averaging only the final checkpoints across mixture variants improves over individual runs, this uses extra compute and has not been tested against single-run averaging under the same token budget.
We therefore ask:
\begin{tcolorbox}[
  colback=black!6,
  colframe=black!6,
  boxrule=0pt,
  arc=2pt,
  left=8pt,
  right=8pt,
  top=4pt,
  bottom=4pt,
  before skip=3pt,
  after skip=4pt
]
  \centering\itshape
  Q: Can merging checkpoints across nearby data mixtures outperform single-run averaging, even under the same total token budget?
\end{tcolorbox}

\begin{figure}[t]
  \centering
  \begin{subfigure}[b]{0.475\linewidth}
    \centering
    \raisebox{0.16in}{\includegraphics[width=\linewidth]{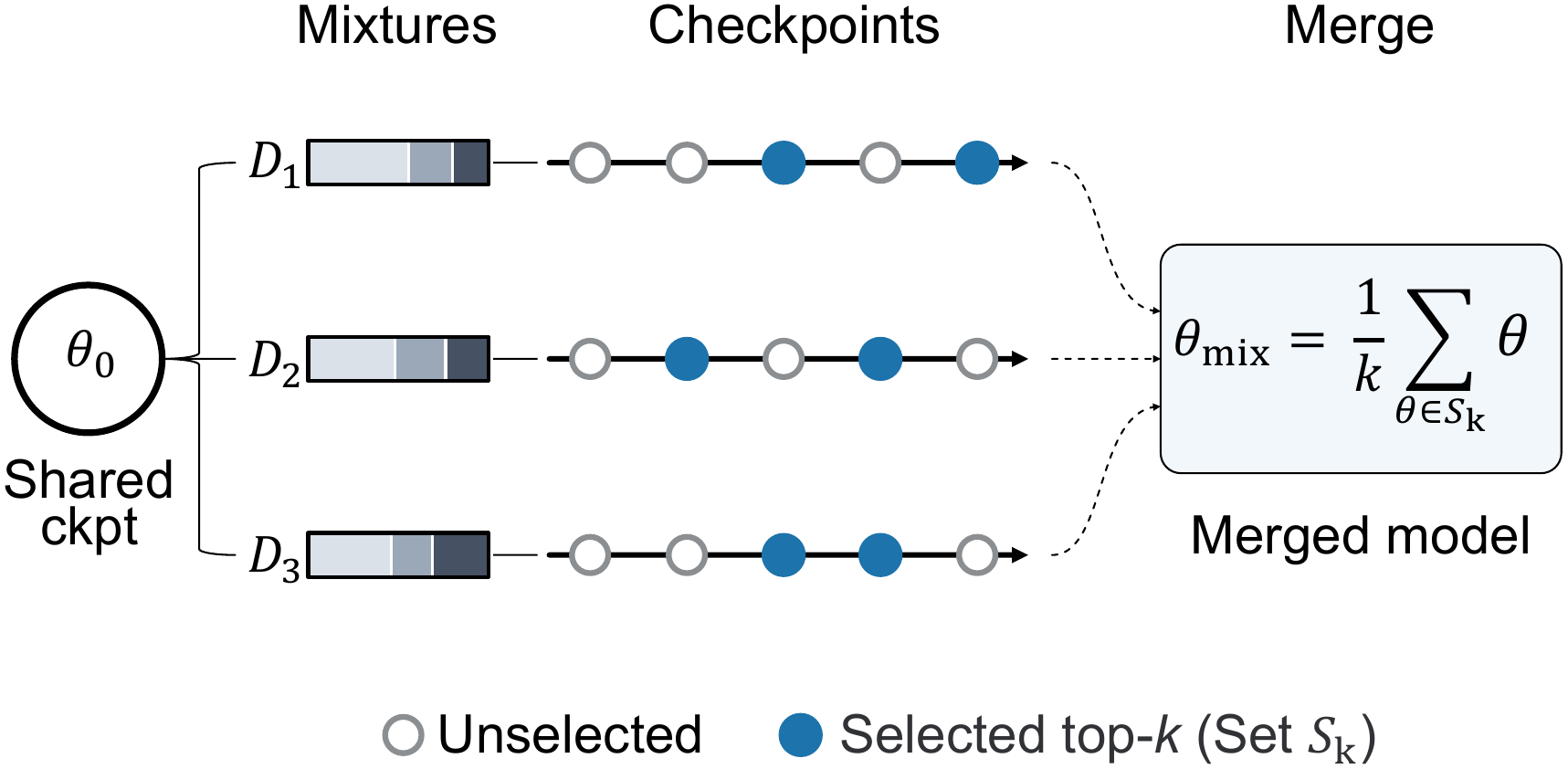}}
    \caption{\mixmerge Overview}
    \label{fig:visual-alg}
  \end{subfigure}\hfill
  \begin{subfigure}[b]{0.310\linewidth}
    \centering
    \includegraphics[width=\linewidth]{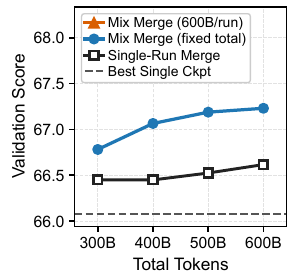}
    \caption{Token Scaling}
    \label{fig:visual-budget}
  \end{subfigure}\hfill
  \begin{subfigure}[b]{0.195\linewidth}
    \centering
    \includegraphics[width=\linewidth]{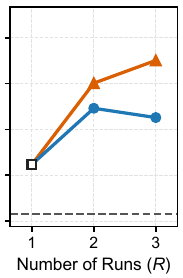}
    \caption{Run Scaling}
    \label{fig:visual-runs}
  \end{subfigure}
  \caption{\textbf{Method overview and 124B MoE results (average validation score across $35$ benchmarks).}
    \textbf{(a)} Given multiple runs trained from a shared checkpoint $\theta_0$ on slightly different data mixtures $D_i$, \mixmerge selects top periodic checkpoints across them and averages their weights.
    \textbf{(b)} Under the same total \textbf{final-stage} token budget ($300\mathrm{B}$--$600\mathrm{B}$), the best configuration beats single-run averaging at every budget, and even beats a $600\mathrm{B}$ single-run merge with only $300\mathrm{B}$ total tokens.
    \textbf{(c)} Scaling with the number of runs $R$: two strong runs work best under a fixed total budget ($600\mathrm{B}/R$ per run), whereas merging complete $600\mathrm{B}$ runs improves further from two to three runs.}
  \label{fig:visual-abstract}
  \vspace{-14pt}
\end{figure}

In this paper, we show that the answer is yes and propose \mixmerge, a simple method for merging checkpoints across pre-training data mixtures (\Cref{fig:visual-alg}).
Given multiple runs trained from the same pre-trained checkpoint on \emph{slightly different data mixtures}, \mixmerge averages their top periodic checkpoints based on validation score across runs.
On Ling-3.0-flash (124B MoE) \citep{ling2026flash}, this outperforms single-run checkpoint averaging even under the same total training tokens, showing that the gain does not simply come from extra compute (\Cref{fig:visual-budget}).
When combining full-token runs available from multiple trials, the gain grows even larger (\Cref{fig:visual-runs}).

We summarize our main contributions below:
\begin{itemize}[leftmargin=*, itemsep=1pt, topsep=1pt, parsep=0pt]
  \item \textbf{Method.} We propose \mixmerge, which averages validation-selected periodic checkpoints across runs on nearby data mixtures at no extra training or inference cost, with two selection strategies: balanced per-run selection and global top-$k$ selection (\Cref{sec:method}).
  \item \textbf{Experiments.} Across $613$ models ($466$ merges; $21{,}455$ evaluations) on Ling-3.0-flash (124B) and Ling-3.0-tiny (7.9B) \citep{ling2026tiny}, \mixmerge beats single-run averaging under matched token budgets at 124B and gains further with complete runs, with Balanced and Global Top-$k$ performing similarly overall.
  Gains are smaller on 7.9B (up to $+0.20$), while vision-language and financial 124B variants also improve consistently (\Cref{sec:experiments}, \Cref{app:sweep,app:small-scale,app:vlm,app:fin}).
  \item \textbf{Theoretical intuition.} From a local convex-optimization perspective, we analyze why averaging across nearby mixtures beats single-run averaging, why balanced per-run weighting helps, and why gains diminish as more runs are merged (\Cref{sec:analysis}).
\end{itemize}

\section{Related Work}
\label{sec:related}

\textbf{Weight averaging in pre-training.}
Weight averaging has a long history in stochastic convex optimization: Polyak-Ruppert averaging combines stochastic gradient descent (SGD) iterates along a single trajectory to reduce variance and achieve optimal convergence \citep{ruppert1988efficient,polyak1992acceleration}.
In deep learning and LLM pre-training, single-trajectory checkpoint averaging reduces optimization noise \citep{izmailov2018swa,sanyal2023early,zhou2026extra} and matches learning-rate decay without fixing the training steps in advance \citep{li2025model,tian2025wsm,meterez2026anytime}.
Beyond a single trajectory, OLMo~2 \citep{olmo2025olmo2} averages final checkpoints across annealing runs with different data orders, while Trajectory Soup \citep{huang2026trajectory} averages checkpoints across mid-training runs trained with different optimization hyperparameters on a fixed data distribution.
Instella-MoE \citep{liu2026instellamoe} also averages the final checkpoints of three mid-training variants on different datasets at 16B scale and improves over each individual run.
Related weight-averaging ideas also appear in federated, decentralized, and DiLoCo-style training \citep{mcmahan2017communication,douillard2023diloco,defazio2025smoothing,liu2026rowstochastic,zhu2026surprising}.
Instead of modifying training or averaging only final checkpoints, \mixmerge combines periodic checkpoints offline across nearby-mixture runs.

\textbf{Model merging in post-training.}
Besides pre-training, model merging is also widely used to combine fine-tuned models across tasks, domains, and alignment objectives \citep{goddard2024mergekit,yang2024survey}.
Representative approaches include weight averaging and weighted fusion \citep{wortsman2022soups,matena2022merging,jin2023dataless,rame2023rewarded,rame2024warm}, task-vector and interference-mitigation methods \citep{ilharco2023editing,yadav2023tiesmerging,yu2024language,wang2024localizing,huang2026rainmerging}, and adaptive or evolutionary merging recipes \citep{yang2024adamerging,akiba2025evolutionary}.
The effectiveness of simple weight averaging is closely linked to linear mode connectivity and permutation alignment in a shared low-loss basin \citep{garipov2018loss,frankle2020linear,ainsworth2023git}.

\textbf{Multi-stage pre-training and data mixtures.}
Modern LLMs typically follow an initial general stage with later pre-training stages that shift the data mixture toward long-context, math, coding, and reasoning data \citep{hu2024minicpm,shao2024deepseekmath,yang2025qwen3,team2025every,olmo2025olmo3,glm5team2026glm5,liu2025midtraining}.
Prior work improves training data recipes by optimizing data mixtures \citep{xie2023doremi,ye2025datamixing,liu2025regmix} and generating diverse or reasoning-focused synthetic data \citep{wang2025treesynth,zhou2025proreason}.
In practice, full-scale runs still often test several nearby mixtures \citep{blakeney2024spark,olmo2025olmo2}; rather than discarding all but one, \mixmerge merges their checkpoints at no extra cost.

\section{Method}
\label{sec:method}
In this section, we describe \mixmerge in detail (\Cref{alg:mix-merge}). \Cref{sec:method-merging} describes checkpoint selection and weight averaging across runs, and \Cref{sec:method-budgets} defines the two token-budget settings.
Throughout, all final-stage runs start from the same pre-trained checkpoint $\theta_0$ and follow the decay-free Warmup-Stable-Merge (WSM) setup \citep{tian2025wsm} with a constant learning rate.

\begin{algorithm}[t]
  \caption{\mixmerge}
  \label{alg:mix-merge}
  \begin{algorithmic}[1]
    \Require Checkpoint sets $\{\Theta_r\}_{r=1}^{R}$ from $R$ chosen runs trained from $\theta_0$ on nearby data mixtures $\{D_r\}_{r=1}^{R}$, feasible merge sizes $\mathcal{K}$, selection rule $\in \{\text{Balanced}, \text{Global}\}$
    \For{$r = 1, \ldots, R$}
      \State Evaluate each $\theta \in \Theta_r$ on the validation suite to get $\mathrm{val}(\theta)$
    \EndFor
    \For{$k \in \mathcal{K}$}
      \If{Balanced}
        \State $S_k \gets$ top $k / R$ checkpoints from each $\Theta_r$ ranked by $\mathrm{val}(\theta)$
      \Else
        \State $S_k \gets$ top $k$ checkpoints from $\bigcup_{r=1}^{R}\Theta_r$ ranked by $\mathrm{val}(\theta)$
      \EndIf
      \State $\theta_{\mathrm{mix}}^{(k)} \gets \frac{1}{k}\sum_{\theta \in S_k} \theta$
    \EndFor
    \State \Return $\theta_{\mathrm{mix}}^{(k^\star)}$ where $k^\star = \arg\max_{k \in \mathcal{K}} \mathrm{val}(\theta_{\mathrm{mix}}^{(k)})$
  \end{algorithmic}
\end{algorithm}

\subsection{Checkpoint Selection and Weight Averaging}
\label{sec:method-merging}

Suppose several runs are trained from $\theta_0$ on nearby data mixtures, and we want to merge $R$ of them.
Each chosen run $r \in \{1, \ldots, R\}$ saves a set of periodic checkpoints $\Theta_r$, and each checkpoint $\theta \in \Theta_r$ has a validation score $\mathrm{val}(\theta)$.

Following prior multi-trajectory merging \citep{huang2026trajectory}, we compare two rules for selecting $k$ checkpoints (denoted $S_k$) when runs differ in their data mixtures:
\begin{itemize}[leftmargin=*]
  \item \textbf{Balanced selection.} For $k \in \mathcal{K}$ satisfying $R \mid k$ and $k / R \le \min_r |\Theta_r|$, take the top $k / R$ checkpoints from each $\Theta_r$ ranked by $\mathrm{val}(\theta)$, giving each mixture equal weight ($1 / R$).
  \item \textbf{Global Top-$k$ selection.} For $k \in \mathcal{K}$ with $k \le \sum_{r=1}^{R} |\Theta_r|$, take the overall top $k$ checkpoints from $\bigcup_{r=1}^{R}\Theta_r$ ranked by $\mathrm{val}(\theta)$, without fixing how many come from each run.
\end{itemize}

We then average the selected checkpoints uniformly:
\begin{align}
  \theta_{\mathrm{mix}}^{(k)} = \frac{1}{k} \sum_{\theta \in S_k} \theta.
  \label{eq:mix-merge}
\end{align}
Finally, we evaluate $\theta_{\mathrm{mix}}^{(k)}$ over a small set of candidate values $k \in \mathcal{K}$ and return $\theta_{\mathrm{mix}}^{(k^\star)}$ with $k^\star = \arg\max_{k \in \mathcal{K}} \mathrm{val}(\theta_{\mathrm{mix}}^{(k)})$.
When $R = 1$, this reduces to single-run checkpoint averaging \citep{team2025every,tian2025wsm}.

\subsection{Token-Budget Settings}
\label{sec:method-budgets}

Depending on which checkpoints are included in each $\Theta_r$, we study \mixmerge in two settings:
\begin{itemize}[leftmargin=*]
  \item \textbf{Fixed total budget (same total tokens).} Each of the $R$ runs uses only checkpoints from its first $B / R$ training tokens, matching the $B$ training tokens of a single run.
  \item \textbf{Fixed per-run budget (complete runs).} Each run is trained for the full stage (e.g., $600\mathrm{B}$ tokens), and $\Theta_r$ contains all periodic checkpoints from run $r$.
  This makes full use of all completed runs.
\end{itemize}

Together, these two settings test whether merging nearby mixtures beats single-run averaging under the same total tokens, and how much further it improves when combining completed runs.
We evaluate both settings and compare Balanced and Global Top-$k$ selection in \Cref{sec:experiments}.

\section{Main Results}
\label{sec:experiments}

We evaluate \mixmerge primarily on Ling-3.0-flash (124B MoE), with Ling-3.0-tiny (7.9B MoE) for scale comparison and vision-language and financial 124B variants in the appendices.
Below, we cover the setup (\Cref{sec:experimental-setup}), main $600\mathrm{B}$ results (\Cref{sec:main-results}), budget and run scaling (\Cref{sec:budget-scaling}), merge size $k$ (\Cref{sec:sweep-analysis}), and further analysis (\Cref{sec:further-analysis}).

\subsection{Experimental Setup}
\label{sec:experimental-setup}

\textbf{Models and architecture.}
Our main experiments use Ling-3.0-flash \citep{ling2026flash} (124B total, 5.1B activated parameters), and our scale comparison uses Ling-3.0-tiny \citep{ling2026tiny} (7.9B total, 1.3B activated parameters).
Both models adopt a hybrid-linear sparse MoE architecture that interleaves Kimi Delta Attention (KDA) layers with Multi-Head Latent Attention (MLA) layers, and have completed general pre-training over tens of trillions of tokens before the final stage.
\Cref{tab:model-specs} summarizes both architectures and the exact scale of our checkpoint-merging sweep.
All final-stage runs follow the decay-free WSM setup \citep{tian2025wsm}: they start from the same pre-trained checkpoint $\theta_0$, keep a constant learning rate without decay, and share the same model architecture and optimizer, training for up to $600\mathrm{B}$ tokens per run on 124B ($1.8\mathrm{T}$ tokens across three runs) and $650\mathrm{B}$ tokens per run on 7.9B ($1.95\mathrm{T}$ tokens across three runs).

\begin{table}[ht]
  \centering
  \caption{Model architectures \citep{ling2026flash,ling2026tiny} and scale of our checkpoint-merging sweep across $\{D_1, D_2, D_3\}$.
    Every single and unique merged checkpoint is evaluated on all $35$ benchmarks.}
  \label{tab:model-specs}
  \small
  \setlength{\tabcolsep}{7pt}
  \begin{tabular}{lll}
    \toprule
    Specification & Ling-3.0-flash (124B MoE) & Ling-3.0-tiny (7.9B MoE) \\
    \midrule
    Total / Activated parameters & 124B / 5.1B & 7.9B / 1.3B \\
    Attention layout (KDA : MLA) & 42 layers (35 KDA + 7 MLA, 5:1) & 24 layers (18 KDA + 6 MLA, 3:1) \\
    Dense / Routed / Shared / Active experts & 2 dense; 512 / 1 / 8 & 1 dense; 128 / 1 / 8 \\
    Hidden / Expert FFN / Dense FFN dim. & 2,560 / 768 / 6,144 & 1,536 / 512 / 4,608 \\
    Attention heads / Vocabulary size & 32 / 157,184 & 16 / 157,184 \\
    \midrule
    Final-stage budget per run & $600\mathrm{B}$ ($1.8\mathrm{T}$ across 3 runs) & $650\mathrm{B}$ ($1.95\mathrm{T}$ across 3 runs) \\
    Evaluated single checkpoints & $72$ ($24\,/\,26\,/\,22$ on $D_1/D_2/D_3$) & $75$ ($23\,/\,23\,/\,29$ on $D_1/D_2/D_3$) \\
    Unique merged checkpoints swept & $210$ ($k \in \{2, \ldots, 42\}$) & $256$ ($k \in \{2, \ldots, 42\}$) \\
    Total benchmark evaluations ($\times 35$) & $9{,}870$ ($282$ models) & $11{,}585$ ($331$ models) \\
    \bottomrule
  \end{tabular}
\end{table}

\textbf{Data mixtures.}
We compare three closely related mixtures differing only slightly in composition:
\begin{itemize}[leftmargin=*]
  \item $D_1$: the base mixture without thinking data.
  \item $D_2$: $D_1$ with thinking data added.
  \item $D_3$: $D_1$ with agentic data added.
\end{itemize}

\textbf{Evaluation benchmarks.}
Every checkpoint and merged model is evaluated on the same $35$ benchmarks across three groups: likelihood-based multiple-choice tasks (\textbf{PPL}, $13$ tasks), general generation and coding (\textbf{Gen}, $15$ tasks), and mathematics (\textbf{Math}, $7$ tasks).
All $35$ benchmarks report scores on a $0$--$100$ scale, and the overall \textbf{Validation Score} is their unweighted mean (see \Cref{app:benchmarks} for the full benchmark lists).

\textbf{Baselines.}
We compare \mixmerge against (1) \textbf{Best Single Checkpoint}, the highest-scoring unmerged checkpoint across all runs, and (2) \textbf{Single-Run Merge} ($R = 1$), which averages the top-$k$ checkpoints within a single run \citep{team2025every}.

\textbf{Sweep coverage.}
To make sure our findings are not specific to a single setup, we sweep across all four multi-run combinations ($D_1{+}D_2$, $D_2{+}D_3$, $D_1{+}D_3$, $D_1{+}D_2{+}D_3$), both Balanced and Global Top-$k$ rules, fixed total and complete per-run budgets, and $k \in \{2, \ldots, 42\}$, totaling $613$ models and $21{,}455$ benchmark evaluations (see \Cref{app:sweep} for full details).
Unless otherwise noted, tables and summary plots report the selected merged checkpoint $\theta_{\mathrm{mix}}^{(k^\star)}$ (\Cref{sec:method-merging}) for each merge setup, while \Cref{sec:sweep-analysis} (\Cref{fig:sweep-analysis}) shows the full $k$ sweep and all $121$ merges at $600\mathrm{B}$.

\subsection{Main Results on 124B MoE}
\label{sec:main-results}

\Cref{tab:main-results} reports the $600\mathrm{B}$ results on 124B MoE.
Over the best $600\mathrm{B}$ single-run merge ($66.62$), \mixmerge gains $\mathbf{+0.61}$ under the same $600\mathrm{B}$ total token budget ($66.62 \to 67.23$) and $\mathbf{+1.14}$ when combining complete $600\mathrm{B}$ runs ($66.62 \to 67.75$, or $+1.67$ over the best single checkpoint at $66.08$).

\begin{table}[ht]
  \centering
  \caption{Main results on the 124B MoE model at $600\mathrm{B}$ tokens across the $35$ validation benchmarks.
    Here $k^\star$ is the selected merge size for each setup (\Cref{sec:method-merging}, with $k^\star = 1$ for the single checkpoint), $\Delta$ is the gain over the best $600\mathrm{B}$ single-run merge ($D_3$, computed before rounding), and the best score in each column is in bold.
    Shaded rows highlight the best fixed-total and complete-run \mixmerge results, and we list the strongest two-run pair ($D_1{+}D_3$) here.}
  \label{tab:main-results}
  \small
  \setlength{\tabcolsep}{4.8pt}
  \begin{tabular}{llrrrrrr}
    \toprule
    Regime & Method (Runs) & $k^\star$ & PPL & Gen & Math & Avg $\uparrow$ & $\Delta$ \\
    \midrule
    Single ckpt & Best Single ($D_3$) & 1 & 80.29 & 63.44 & 45.34 & 66.08 & $-0.54$ \\
    \midrule
    \multirow{3}{*}{Single-Run ($600\mathrm{B}$)}
      & $D_2$ & 12 & 80.83 & 64.23 & 43.88 & 66.33 & $-0.29$ \\
      & $D_1$ & 8 & 81.00 & 63.81 & 45.46 & 66.52 & $-0.09$ \\
      & $D_3$ (baseline) & 12 & 80.82 & 64.93 & 43.86 & 66.62 & $0.00$ \\
    \midrule
    \multirow{4}{*}{\shortstack[l]{\mixmerge\\(Fixed total $600\mathrm{B}$)}}
      & 2-run Balanced ($D_1{+}D_3$) & 12 & 81.42 & 64.43 & 46.35 & 67.12 & $+0.51$ \\
      & \cellcolor{gray!10}2-run Global ($D_1{+}D_3$) & \cellcolor{gray!10}12 & \cellcolor{gray!10}81.45 & \cellcolor{gray!10}64.80 & \cellcolor{gray!10}46.04 & \cellcolor{gray!10}67.23 & \cellcolor{gray!10}$+0.61$ \\
      & 3-run Balanced ($D_1{+}D_2{+}D_3$) & 12 & 81.52 & 64.32 & 46.29 & 67.10 & $+0.49$ \\
      & 3-run Global ($D_1{+}D_2{+}D_3$) & 18 & 81.44 & 64.22 & 46.78 & 67.13 & $+0.51$ \\
    \midrule
    \multirow{4}{*}{\shortstack[l]{\mixmerge\\($600\mathrm{B}$ per run)}}
      & 2-run Balanced ($D_1{+}D_3$) & 24 & \textbf{81.80} & 64.82 & 46.64 & 67.49 & $+0.87$ \\
      & 2-run Global ($D_1{+}D_3$) & 24 & 81.72 & 64.74 & \textbf{47.03} & 67.51 & $+0.89$ \\
      & \cellcolor{gtechbg}3-run Balanced ($D_1{+}D_2{+}D_3$) & \cellcolor{gtechbg}9 & \cellcolor{gtechbg}81.76 & \cellcolor{gtechbg}\textbf{65.55} & \cellcolor{gtechbg}46.48 & \cellcolor{gtechbg}\textbf{67.75} & \cellcolor{gtechbg}$\mathbf{+1.14}$ \\
      & 3-run Global ($D_1{+}D_2{+}D_3$) & 18 & 81.73 & 64.98 & 46.94 & 67.59 & $+0.98$ \\
    \bottomrule
  \end{tabular}
\end{table}

Three takeaways stand out from \Cref{tab:main-results}:
\begin{itemize}[leftmargin=*]
  \item \textbf{Complete runs ($\mathbf{+1.14}$), improving all groups at once.}
    Single runs have clear trade-offs ($D_3$ leads on Gen but drops on Math, while $D_1$ shows the opposite).
    Three-run Balanced \mixmerge ($k^\star = 9$) reaches $\mathbf{67.75}$ ($\mathbf{+1.14}$) and beats the strongest single-run merge in every group at once ($+0.76$ PPL, $+0.62$ Gen, and $+1.01$ Math).
  \item \textbf{Same total training tokens ($\mathbf{+0.61}$).}
    Even though single-run averaging already gains $+0.54$ over the best single checkpoint ($66.08 \to 66.62$), all four fixed-total \mixmerge setups beat every single-run merge, peaking at $\mathbf{67.23}$ ($\mathbf{+0.61}$) with $D_1{+}D_3$ ($300\mathrm{B}$ each).
  \item \textbf{Smaller gains from adding more runs.}
    For complete runs, merging two adds $+0.89$ and a third adds another $+0.25$; under a fixed $600\mathrm{B}$ total budget, three runs score slightly lower than two ($67.13$ vs.\ $67.23$).
\end{itemize}

\subsection{Budget Scaling and Run Combinations}
\label{sec:budget-scaling}

\Cref{fig:budget-vs-single} compares all three single-run merges with two-run and three-run \mixmerge across fixed total budgets from $300\mathrm{B}$ to $600\mathrm{B}$ tokens, while \Cref{fig:branch-combos} compares all $16$ run combinations at $600\mathrm{B}$ under both fixed-total and complete-run ($600\mathrm{B}$/run) budgets:

\begin{figure}[ht]
  \centering
  \begin{subfigure}[b]{0.50\linewidth}
    \centering
    \includegraphics[width=\linewidth]{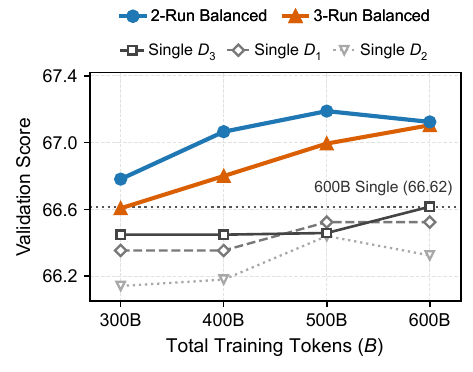}
    \caption{Fixed-Budget Scaling ($300\mathrm{B}$--$600\mathrm{B}$)}
    \label{fig:budget-vs-single}
  \end{subfigure}\hfill
  \begin{subfigure}[b]{0.47\linewidth}
    \centering
    \includegraphics[width=\linewidth]{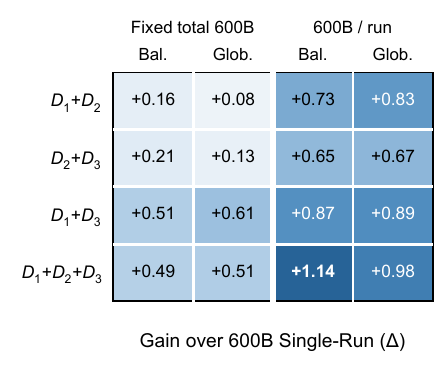}
    \caption{Run Combinations at $600\mathrm{B}$ ($\Delta$)}
    \label{fig:branch-combos}
  \end{subfigure}
  \caption{\textbf{Fixed-budget scaling and run combinations on the 124B MoE model.}
    \textbf{(a)} Under fixed total token budgets $B \in \{300\mathrm{B}, 400\mathrm{B}, 500\mathrm{B}, 600\mathrm{B}\}$ ($B/R$ per run), \mixmerge ($D_1{+}D_3$ for two-run) beats all three single-run merges at every budget, and the balanced two-run merge at $300\mathrm{B}$ ($66.78$) already beats the best $600\mathrm{B}$ single-run merge ($66.62$).
    \textbf{(b)} Validation Score gain ($\Delta$) over the best $600\mathrm{B}$ single-run merge ($66.62$) across all $16$ pairwise and three-run setups under both fixed-total ($600\mathrm{B}$) and complete-run ($600\mathrm{B}$/run) budgets; every setup is positive.}
  \label{fig:budget-scaling}
\end{figure}

\begin{itemize}[leftmargin=*]
\item \textbf{Strong pairs win at every budget, beating $600\mathrm{B}$ single-run with half the tokens.}
  Across $300\mathrm{B}$--$600\mathrm{B}$ total tokens, $D_1{+}D_3$ beats the best single-run merge by $+0.33$ to $+0.66$, and reaches $66.78$ at $300\mathrm{B}$ ($150\mathrm{B}$ per run) vs.\ $66.62$ for the best $600\mathrm{B}$ single-run merge.
  At $300\mathrm{B}$, pairs with the weaker $D_2$ ($D_1{+}D_2$, $D_2{+}D_3$) fall below $D_3$ ($66.45$, \Cref{tab:124b-all-budgets}), so stronger runs should be preferred under fixed token budgets.
  \item \textbf{Two runs beat three runs under a fixed total budget.}
  Across $300\mathrm{B}$--$600\mathrm{B}$ total tokens, the best two-run pair ($D_1{+}D_3$) beats three runs because splitting three ways leaves each run too short ($100\mathrm{B}$--$200\mathrm{B}$); once each run gets the full $600\mathrm{B}$ (\Cref{tab:main-results}), three runs take the lead.
   \item \textbf{Balanced and Global Top-$k$ tie overall.}
  Across the $20$ comparisons on 124B (\Cref{tab:124b-all-budgets}), each rule wins $10$ times.
  Balanced does better on $D_1{+}D_3$ and $D_1{+}D_2{+}D_3$ across $300\mathrm{B}$--$500\mathrm{B}$ ($+0.06$ to $+0.17$) and reaches the top score overall ($67.75$).
  Global Top-$k$ tends to do better on $D_1{+}D_2$ and $D_2{+}D_3$ at $300\mathrm{B}$--$500\mathrm{B}$ ($5/6$ cases), where $D_2$ is much weaker.
\item \textbf{With enough tokens, every combination beats single-run averaging (\Cref{fig:branch-combos}).}
  Starting from $500\mathrm{B}$, all pairwise and three-run setups beat the best single-run merge (\Cref{tab:124b-all-budgets}).
  Even though $D_2$ is much weaker, \mixmerge still pulls it above $D_3$ at $600\mathrm{B}$, and adding $D_2$ to $D_1{+}D_3$ at $600\mathrm{B}$/run raises the best score from $67.51$ to $67.75$.
\end{itemize}

\subsection{Effect of Merge Size and Consistency Across Setups}
\label{sec:sweep-analysis}

\begin{figure}[ht]
  \centering
  \begin{subfigure}[b]{0.50\linewidth}
    \centering
    \includegraphics[width=\linewidth]{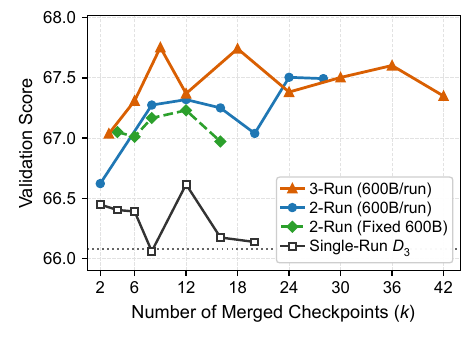}
    \caption{Effect of Merge Size $k$ at $600\mathrm{B}$}
    \label{fig:k-sensitivity}
  \end{subfigure}\hfill
  \begin{subfigure}[b]{0.47\linewidth}
    \centering
    \includegraphics[width=\linewidth]{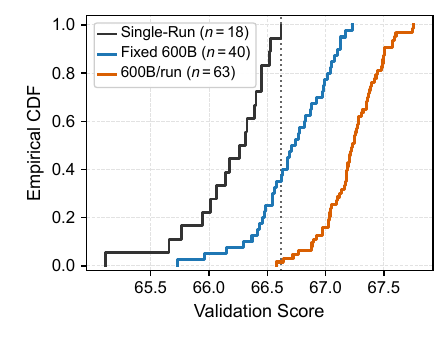}
    \caption{Empirical CDF of All $121$ $600\mathrm{B}$ Merges}
    \label{fig:sweep-dist}
  \end{subfigure}
  \caption{\textbf{Effect of merge size $k$ and score CDF of all $600\mathrm{B}$ merges on 124B MoE.}
    \textbf{(a)} Validation Score for $k$ from $2$ to $42$ (dotted line marks the best single checkpoint, $66.08$): single-run averaging ($D_3$) stays between $66.1$ and $66.6$, while \mixmerge stays higher for every $k \ge 4$ in both fixed-total ($D_1{+}D_3$ Global) and complete-run settings ($D_1{+}D_3$ Global; $D_1{+}D_2{+}D_3$ Balanced).
    \textbf{(b)} Empirical CDF of $600\mathrm{B}$ merges across all settings (dotted vertical line marks the best $600\mathrm{B}$ single-run merge, $66.62$); $26/40$ fixed-total merges and $62/63$ complete-run merges outperform it.}
  \label{fig:sweep-analysis}
\end{figure}

To check whether the gains in \Cref{tab:main-results} depend on a specific $k$ or one ``lucky'' setup, \Cref{fig:sweep-analysis} plots how scores change with $k$ and shows the empirical cumulative distribution function (CDF) of all $121$ unique $600\mathrm{B}$ merges tested on the 124B model.

\begin{itemize}[leftmargin=*]
  \item \textbf{Works across a wide range of $k$ (\Cref{fig:k-sensitivity}).}
    Single-run averaging stops improving early and never passes $66.62$ for $k \in \{2, \ldots, 20\}$.
    In contrast, fixed-total $D_1{+}D_3$ stays in $66.97$--$67.23$ for $k \in \{4, \ldots, 16\}$, and three-run Balanced ($600\mathrm{B}$/run) stays in $67.04$--$67.75$ from $k = 3$ to $k = 42$ (peaking at $67.75$ for $k = 9$ and $67.74$ for $k = 18$).
  \item \textbf{Most merged setups beat single-run averaging (\Cref{fig:sweep-dist}).}
    Across all $121$ unique $600\mathrm{B}$ merges on 124B, the median score rises from $66.29$ (Single-Run, $n = 18$) to $66.72$ (Fixed $600\mathrm{B}$, $n = 40$) and $67.23$ ($600\mathrm{B}$/run, $n = 63$).
    Even the median $600\mathrm{B}$/run merge is $+0.61$ above the best single-run merge, and $62$ of $63$ setups win.
\end{itemize}

\subsection{Further Analysis}
\label{sec:further-analysis}

Next, we repeat the experiments on the smaller 7.9B MoE model (see full results in \Cref{app:small-scale}) and test \mixmerge on vision-language and financial variants of our 124B MoE model:

\begin{itemize}[leftmargin=*]
  \item \textbf{Gains are much smaller at 7.9B than at 124B ($\mathbf{5}$--$\mathbf{6\times}$ gap).}
    On 7.9B MoE, the best two-run \mixmerge still beats single-run averaging at every fixed total budget, and complete three-run merging peaks at $+0.20$, but the gains are much smaller and more sensitive to run quality and token count.
    At 124B, merging improves all three benchmark groups at once.
  \item \textbf{Vision-language MoE (\Cref{app:vlm}).}
    On Ling-3.0-flash-VL \citep{ling2026flashvl}, a vision-language variant of our 124B MoE model, a two-run \mixmerge beats a single-run merge by $+0.65$ ($82.32 \to 82.97$) and a single checkpoint by $+2.35$ across $23$ image-text benchmarks, improving all four task categories.
  \item \textbf{Financial MoE (\Cref{app:fin}).}
    On a financial variant of our 124B MoE model, a three-run \mixmerge beats a single-run merge by $+1.00$ ($69.04 \to 70.04$) and a single checkpoint by $+2.96$ across $47$ tasks, improving both the $12$ financial ($+0.45$) and $35$ general tasks ($+1.19$).
\end{itemize}

\section{Theoretical Intuition}
\label{sec:analysis}

In this section, we give a simple theoretical analysis of why \mixmerge beats single-run checkpoint averaging even under the same total training tokens.
We first split the error into within-run noise and data-mixture deviation (\Cref{sec:analysis-decomp}), and then analyze the expected loss of the merged model and connect it to the experiments above (\Cref{sec:analysis-risk}).

\subsection{Two-Level Error Decomposition}
\label{sec:analysis-decomp}

To see how merging across data mixtures differs from single-run averaging, we separate two sources of error in both gradient space and parameter space.
Let $\mathcal{P}$ be an ideal target distribution with population loss $L(\theta) = \mathbb{E}_{z \sim \mathcal{P}}[\ell(\theta; z)]$.\footnote{We treat $L(\theta)$ under $\mathcal{P}$ as the ideal target objective we want to minimize; in practice $\mathcal{P}$ is unknown, and each training mixture $D_r$ only approximates it.}
On run $r$ trained with data mixture $D_r$, let $L_{D_r}(\theta)$ be the empirical loss over $D_r$ and $\widehat{L}_{r,t}(\theta)$ be the mini-batch loss at step $t$.
The stochastic gradient decomposes into two error terms:
\begin{align}
  \nabla \widehat{L}_{r,t}(\theta)
  = \nabla L(\theta)
  + \underbrace{\big[\nabla L_{D_r}(\theta) - \nabla L(\theta)\big]}_{\boldsymbol{\zeta}_r(\theta)}
  + \underbrace{\big[\nabla \widehat{L}_{r,t}(\theta) - \nabla L_{D_r}(\theta)\big]}_{\boldsymbol{\xi}_{r,t}(\theta)}.
  \label{eq:grad-decomp}
\end{align}
Under unbiased mini-batch sampling, $\mathbb{E}_{\xi}[\boldsymbol{\xi}_{r,t}(\theta) \mid D_r, \theta] = 0$. 
Prior work mitigates this stochastic noise $\boldsymbol{\xi}_{r,t}(\theta)$ during training through optimization methods~\citep{loshchilov2019decoupled,cutkosky2019momentum,zhou2025bsfa,liu2026bregman} as well as single-run checkpoint averaging~\citep{li2025model,tian2025wsm,zhou2026extra}.
By contrast, the data-mixture bias $\boldsymbol{\zeta}_r(\theta)$ is fixed by $D_r$ and cannot be removed within a single run.

We can write a similar decomposition directly in parameter space.
In the late stable stage under a constant learning rate, let $\bar{\theta}_r = \mathbb{E}_{\xi}[\theta_{r,t} \mid D_r]$ be the mean parameter of run $r$ over mini-batch randomness $\xi$, and let $\bar{\theta} = \mathbb{E}_D[\bar{\theta}_r]$ be the average across nearby data mixtures.
Then
\begin{align}
  \theta_{r,t}
  = \bar{\theta}
  + \underbrace{\big[\bar{\theta}_r - \bar{\theta}\big]}_{\mathbf{u}_r}
  + \underbrace{\big[\theta_{r,t} - \bar{\theta}_r\big]}_{\mathbf{v}_{r,t}}.
  \label{eq:param-decomp}
\end{align}
Here $\mathbf{v}_{r,t}$ captures within-run noise along a single training run, which single-run checkpoint averaging can reduce, while $\mathbf{u}_r$ captures the mixture deviation from $D_r$, which only averaging across different nearby mixtures can reduce.
We make the following assumptions on the two terms:
\begin{itemize}[leftmargin=*]
  \item \textbf{Mixture deviation $\mathbf{u}_r$.} Modeling the mixtures $\{D_r\}_{r=1}^{R}$ as correlated draws from a family of nearby recipes, $\mathbf{u}_r = \bar{\theta}_r - \bar{\theta}$ has zero mean ($\mathbb{E}_D[\mathbf{u}_r] = 0$) and covariance $\operatorname{Cov}_D(\mathbf{u}_r) = \Sigma_D$.
  Because nearby mixtures share most of the training data and start from $\theta_0$, deviations across distinct runs ($r \neq r'$) are correlated: $\operatorname{Cov}_D(\mathbf{u}_r, \mathbf{u}_{r'}) = \rho_D \Sigma_D$ with $\rho_D \in (0, 1)$.
  \item \textbf{Within-run noise $\mathbf{v}_{r,t}$.} Zero mean given $D_r$ ($\mathbb{E}_{\xi}[\mathbf{v}_{r,t} \mid D_r] = 0$) with covariance $\mathbb{E}_D[\operatorname{Cov}_{\xi}(\mathbf{v}_{r,t} \mid D_r)] = \Sigma_{\xi}$, independent across runs given $\{D_r\}_{r=1}^{R}$.
  Because checkpoints share optimization history, different steps ($t \neq t'$) are correlated: $\mathbb{E}_D[\operatorname{Cov}_{\xi}(\mathbf{v}_{r,t}, \mathbf{v}_{r,t'} \mid D_r)] = \rho_{\xi} \Sigma_{\xi}$ with $\rho_{\xi} \in (0, 1)$.
\end{itemize}
Since $\mathbf{u}_r$ and $\mathbf{v}_{r,t}$ are uncorrelated, $\operatorname{Cov}_{D,\xi}(\theta_{r,t}) = \Sigma_D + \Sigma_{\xi}$.
\Cref{tab:notation} summarizes the notation used in this section.

\begin{table}[t]
  \centering
  \caption{Summary of notation used in \Cref{sec:analysis}.}
  \label{tab:notation}
  \small
  \renewcommand{\arraystretch}{1.1}
  \setlength{\tabcolsep}{7pt}
  \begin{tabular}{ll}
    \toprule
    Symbol & Meaning \\
    \midrule
    $L(\theta),\; H$ & Population loss on $\mathcal{P}$ and its Hessian at $\bar{\theta}$ \\
    $\bar{\theta}_r,\; \bar{\theta}$ & Run-$r$ mean ($\mathbb{E}_{\xi}[\theta_{r,t}\mid D_r]$) and mixture mean ($\mathbb{E}_D[\bar{\theta}_r]$) \\
    $\mathbf{u}_r,\; \Sigma_D,\; \rho_D$ & Mixture deviation of run $r$, its covariance, and cross-run correlation ($r \neq r'$) \\
    $\mathbf{v}_{r,t},\; \Sigma_{\xi},\; \rho_{\xi}$ & Within-run optimization noise at step $t$, its covariance, and within-run correlation ($t \neq t'$) \\
    $k_r,\; w_r$ & Number of checkpoints taken from run $r$ and its weight ($w_r = k_r / k$) \\
    \bottomrule
  \end{tabular}
\end{table}

\subsection{Why Cross-Run Averaging Works}
\label{sec:analysis-risk}

Suppose a merge averages $k$ checkpoints in total, taking $k_r$ checkpoints from run $r$ ($\sum_{r=1}^{R} k_r = k$), so that run $r$ contributes weight $w_r = k_r / k$ to the average.
In particular, Balanced \mixmerge uses equal weights $w_r = 1 / R$, whereas Global Top-$k$ can assign unequal weights across runs.
Plugging~\Cref{eq:param-decomp} into~\Cref{eq:mix-merge} gives
\begin{align}
  \theta_{\mathrm{mix}}^{(k)} - \bar{\theta} = \bar{\mathbf{u}} + \bar{\mathbf{v}},
  \qquad
  \bar{\mathbf{u}} := \sum_{r=1}^{R} w_r \mathbf{u}_r,
  \quad
  \bar{\mathbf{v}} := \frac{1}{k}\sum_{\theta_{r,t} \in S_k} \mathbf{v}_{r,t}.
\end{align}
\citet{meterez2026defense} show that a local quadratic model closely tracks LLM training dynamics over local windows and becomes more accurate in late-stage training.
Because our runs start from the same late-stage checkpoint $\theta_0$ and cover a relatively short final-stage window, we approximate the loss near $\bar{\theta}$ by a quadratic with $H \succeq 0$:
\begin{align}
  L(\theta) - L(\bar{\theta}) \approx \nabla L(\bar{\theta})^\top (\theta - \bar{\theta}) + \frac{1}{2}(\theta - \bar{\theta})^\top H (\theta - \bar{\theta}),
  \label{eq:quad-risk}
\end{align}
where $H$ is the Hessian at $\bar{\theta}$.

\begin{proposition}
\label{prop:mix-merge-risk}(Proof in~\Cref{app:proof}.)
Under~\Cref{eq:param-decomp,eq:quad-risk}, let $S_k$ be a fixed set of $k$ checkpoint indices with $k_r$ checkpoints from run $r$ and weights $w_r = k_r / k$.
Then the expected loss difference relative to $\bar{\theta}$ satisfies
\begin{align}
  \begin{split}
  \mathbb{E}_{D,\xi}\big[L(\theta_{\mathrm{mix}}^{(k)}) - L(\bar{\theta})\big]
  \approx {}&
  \frac{1}{2}\operatorname{tr}(H\Sigma_D)\!\left[\rho_D + (1 - \rho_D)\sum_{r=1}^{R} w_r^2\right] \\
  &+ \frac{1}{2}\operatorname{tr}(H\Sigma_{\xi})\!\left[\rho_{\xi} \sum_{r=1}^{R} w_r^2 + \frac{1 - \rho_{\xi}}{k}\right].
  \end{split}
  \label{eq:mix-merge-risk}
\end{align}
Balanced \mixmerge ($w_r = 1/R$) minimizes the right-hand side of~\Cref{eq:mix-merge-risk} over $\{w_r\}_{r=1}^{R}$:
\begin{align}
  \mathbb{E}_{D,\xi}\big[L(\theta_{\mathrm{mix}}^{(k)}) - L(\bar{\theta})\big]
  \approx
  \frac{1}{2}\operatorname{tr}(H\Sigma_D)\!\left(\rho_D + \frac{1 - \rho_D}{R}\right)
  + \frac{1}{2}\operatorname{tr}(H\Sigma_{\xi})\!\left(\frac{\rho_{\xi}}{R} + \frac{1 - \rho_{\xi}}{k}\right).
  \label{eq:balanced-risk}
\end{align}
\end{proposition}
\begin{remark}
As in prior simplified local analyses of LLM training and checkpoint averaging \citep{meterez2026anytime,meterez2026defense,zhou2026extra}, we use an idealized local model to analyze the main effect.
Given the complexity of LLM training, we leave data-dependent top-$k$ selection and full non-convex dynamics as future work.
\end{remark}

Combining \Cref{prop:mix-merge-risk} with \Cref{sec:experiments} gives four main takeaways under our settings:

\textbf{Why merging multiple runs beats a single run.}
For a single run ($R = 1$), averaging more checkpoints only reduces the $(1 - \rho_{\xi})/k$ term in~\Cref{eq:balanced-risk}.
Even as $k$ grows, the error cannot drop below $\frac{1}{2}\operatorname{tr}(H\Sigma_D) + \frac{\rho_{\xi}}{2}\operatorname{tr}(H\Sigma_{\xi})$.
Merging $R > 1$ runs lowers the $\rho_{\xi} / R$ term, and using different mixtures ($\rho_D < 1$) lowers the $\Sigma_D$ term too.

\textbf{Why balanced weighting helps.}
In~\Cref{eq:mix-merge-risk}, both the $\Sigma_D$ and $\rho_{\xi}\Sigma_{\xi}$ terms depend on $\sum_{r=1}^{R} w_r^2$.
By Cauchy-Schwarz, $\sum_{r=1}^{R} w_r^2 \ge 1 / R$, with equality only when $w_r = 1 / R$.
Thus under this symmetric model, equal weights give the lowest variance; when one run is clearly stronger than the others, this symmetry breaks and Global Top-$k$ can outperform Balanced selection.

\textbf{Diminishing returns and fixed-budget trade-off.}
In~\Cref{eq:balanced-risk}, the part of the error that depends on $R$ drops as $1/R$: going from $1$ to $2$ runs cuts it in half, while adding a third run cuts only another $1/6$.
With a fixed total budget $B$, each run gets only $B / R$ tokens.
Once shorter runs lose more quality than the $1/R$ gain recovers, adding another run hurts performance (for example, $R = 3$ under a fixed $600\mathrm{B}$ total budget in \Cref{fig:visual-runs}).

\textbf{Why mixtures should stay close.}
More diverse mixtures give a smaller $\rho_D$ and larger gains from averaging, but our local quadratic model (\Cref{eq:quad-risk}) applies only while checkpoints remain in a shared low-loss region \citep{garipov2018loss,frankle2020linear}; pushing mixtures too far apart would break this assumption.

\section{Discussion and Limitations}
\label{sec:discussion}

\textbf{When to use \mixmerge.}
In our experiments, two runs ($R = 2$) work best when the total token budget is fixed, whereas merging three full-token runs gives a further gain.
Balanced and Global Top-$k$ are similar overall: Balanced works well when runs have close quality, while Global Top-$k$ is safer when one run is much weaker or stronger. 

\textbf{Why simple uniform averaging?}
Before settling on uniform averaging, we also explored many complex merging algorithms, including optimization- and loss-landscape-motivated methods, polar-decomposition variants inspired by Muon, validation-score-weighted averaging, and layer-wise merging.
Although some of these variants occasionally outperformed uniform averaging on specific combinations, none produced consistent gains across setups and budgets while adding extra hyperparameters and engineering overhead.
In practice, simple uniform averaging was the most reliable choice overall, consistent with our analysis in \Cref{sec:analysis}.

\textbf{Compute and evaluation cost.}
Our fixed-total comparison matches pre-training tokens across runs, though ranking checkpoints and evaluating merges over $k \in \mathcal{K}$ adds evaluation cost.
Because periodic checkpoints are usually evaluated during training anyway and weight averaging takes only a few minutes on CPUs, this cost is small compared to the training itself.

\textbf{Limitations.}
The exact boundaries where \mixmerge delivers clear gains are not yet fully understood.
On the model side, we see a sharp gap between 7.9B and 124B, leaving open how the gains scale across intermediate model sizes and architectures.
On the data side, all runs in our study use closely related mixtures; how far data mixtures can differ before linear averaging breaks down, and how to measure that distance in advance, remain open questions.
On the evaluation side, we use the same $35$ benchmarks for selection and reporting because they already cover a broad range of tasks and evaluating all $613$ models on a separate held-out suite is too costly.

\section{Conclusion}
\label{sec:conclusion}

We present \mixmerge, a simple weight-averaging method that turns multiple late-stage pre-training runs on nearby data mixtures into a stronger base model at no extra training or inference cost.
On 124B general pre-training, cross-mixture averaging beats single-run averaging even under matched total training tokens, and complete-run merging also improves 124B vision-language and financial MoE variants (while gains at 7.9B are much smaller). Our local quadratic analysis connects this improvement to cancelling mixture-specific deviation alongside within-run noise.
In practice, rather than discarding weaker runner-up runs, teams can treat nearby late-stage runs as complementary inputs for merging, and future pre-training pipelines can design multi-mixture schedules and merging strategies jointly.

\setlength{\bibsep}{3.5pt}
\bibliographystyle{plainnat}
\bibliography{refrence}

\clearpage
\appendix
\crefalias{section}{appendix}
\startcontents[appendix]
{\Large\bfseries Appendix\par}
\vspace{4pt}
\hrule height 0.7pt
\vspace{4pt}
\titlecontents{section}[1.4em]{\small\addvspace{2pt}}{\contentslabel{1.4em}}{\hspace*{-1.4em}}{\titlerule*[0.5pc]{.}\contentspage}
\printcontents[appendix]{l}{1}{\setcounter{tocdepth}{2}}
\vspace{6pt}
\hrule height 0.7pt
\vspace{10pt}
\section{Experimental Sweep Details and Complete 124B Results}
\label{app:sweep}

To verify that our conclusions do not rely on one specific ``lucky'' setting, we sweep across token budgets, all run combinations, both selection rules, and dense candidate sets of $k$.
\Cref{tab:sweep-overview} summarizes the scale of our controlled text sweeps on Ling-3.0-flash (124B) and Ling-3.0-tiny (7.9B) ($613$ unique checkpoints and $21{,}455$ individual benchmark evaluations in total).
For single-run and fixed-total merges we sweep feasible $k \in \{2, \ldots, 20\}$ on 124B and additionally include $k \in \{24, 28\}$ on 7.9B (which, together with its longer $650\mathrm{B}$ horizon and slightly larger candidate pool, yields $256$ unique merged checkpoints vs.\ $210$ on 124B); for complete-run merges we sweep up to $k = 28$ for two-run mixes and $k = 42$ for three-run mixes.
We also run full checkpoint sweeps on the vision-language and financial 124B variants; for space, \Cref{app:vlm} and \Cref{app:fin} report only the best single checkpoint, single-run merge, and \mixmerge model for each.

\begin{table}[ht]
  \centering
  \caption{Summary of evaluated checkpoints and benchmark runs in our controlled text sweeps across $\{D_1, D_2, D_3\}$.
    All counts report unique checkpoints after deduplicating identical merged weights across budgets.}
  \label{tab:sweep-overview}
  \footnotesize
  \setlength{\tabcolsep}{4.8pt}
  \begin{tabular}{llrrrrr}
    \toprule
    Model & Setting & Tasks & Single & Merged & Total & Evals \\
    \midrule
    Ling-3.0-flash (124B) & 3 runs ($D_1, D_2, D_3$), $300\mathrm{B}$--$600\mathrm{B}$ & 35 & 72 & 210 & 282 & 9,870 \\
    Ling-3.0-tiny (7.9B) & 3 runs ($D_1, D_2, D_3$), $350\mathrm{B}$--$650\mathrm{B}$ & 35 & 75 & 256 & 331 & 11,585 \\
    \midrule
    \textbf{Total} & & & \textbf{147} & \textbf{466} & \textbf{613} & \textbf{21,455} \\
    \bottomrule
  \end{tabular}
\end{table}

\Cref{tab:124b-all-budgets} reports the best score and selected merge size $k^\star$ across every budget and run combination swept on Ling-3.0-flash (124B), covering all three single runs and all four multi-run combinations under Balanced and Global Top-$k$ selection.

\begin{table}[ht]
  \centering
  \caption{Complete 124B MoE results across all fixed total budgets ($300\mathrm{B}$--$600\mathrm{B}$) and complete runs ($600\mathrm{B}$/run).
    Each cell reports Score ($k^\star$), showing the $35$-benchmark mean and the selected merge size $k^\star$ for each setup (\Cref{sec:method-merging}); bold marks the best score in each column.}
  \label{tab:124b-all-budgets}
  \small
  \setlength{\tabcolsep}{5.2pt}
  \renewcommand{\arraystretch}{1.08}
  \begin{tabular}{llrrrrr}
    \toprule
    \multirow{2}{*}{Runs} & \multirow{2}{*}{Selection} & \multicolumn{4}{c}{Fixed Total Budget} & Complete \\
    \cmidrule(lr){3-6} \cmidrule(lr){7-7}
     & & $300\mathrm{B}$ & $400\mathrm{B}$ & $500\mathrm{B}$ & $600\mathrm{B}$ & $600\mathrm{B}$/run \\
    \midrule
    $D_1$ & Single-Run & 66.35 {\scriptsize(6)} & 66.35 {\scriptsize(6)} & 66.52 {\scriptsize(8)} & 66.52 {\scriptsize(8)} & 66.52 {\scriptsize(8)} \\
    $D_2$ & Single-Run & 66.14 {\scriptsize(2)} & 66.18 {\scriptsize(12)} & 66.44 {\scriptsize(8)} & 66.33 {\scriptsize(12)} & 66.33 {\scriptsize(12)} \\
    $D_3$ & Single-Run & 66.45 {\scriptsize(2)} & 66.45 {\scriptsize(2)} & 66.46 {\scriptsize(12)} & 66.62 {\scriptsize(12)} & 66.62 {\scriptsize(12)} \\
    \midrule
    \multirow{2}{*}{$D_1{+}D_2$}
      & Balanced & 66.15 {\scriptsize(8)} & 66.61 {\scriptsize(8)} & 66.62 {\scriptsize(12)} & 66.78 {\scriptsize(6)} & 67.35 {\scriptsize(20)} \\
      & Global   & 66.18 {\scriptsize(12)} & 66.25 {\scriptsize(12)} & 66.72 {\scriptsize(16)} & 66.69 {\scriptsize(16)} & 67.45 {\scriptsize(16)} \\
    \addlinespace[2pt]
    \multirow{2}{*}{$D_2{+}D_3$}
      & Balanced & 66.13 {\scriptsize(8)} & 66.51 {\scriptsize(8)} & 66.74 {\scriptsize(4)} & 66.83 {\scriptsize(4)} & 67.27 {\scriptsize(16)} \\
      & Global   & 66.38 {\scriptsize(6)} & 66.55 {\scriptsize(8)} & 66.95 {\scriptsize(12)} & 66.74 {\scriptsize(12)} & 67.29 {\scriptsize(6)} \\
    \addlinespace[2pt]
    \multirow{2}{*}{$D_1{+}D_3$}
      & Balanced & \textbf{66.78} {\scriptsize(6)} & \textbf{67.07} {\scriptsize(12)} & \textbf{67.19} {\scriptsize(12)} & 67.12 {\scriptsize(12)} & 67.49 {\scriptsize(24)} \\
      & Global   & 66.73 {\scriptsize(8)} & 66.99 {\scriptsize(6)} & 67.13 {\scriptsize(12)} & \textbf{67.23} {\scriptsize(12)} & 67.51 {\scriptsize(24)} \\
    \addlinespace[2pt]
    \multirow{2}{*}{$D_1{+}D_2{+}D_3$}
      & Balanced & 66.61 {\scriptsize(6)} & 66.80 {\scriptsize(9)} & 66.99 {\scriptsize(12)} & 67.10 {\scriptsize(12)} & \cellcolor{gtechbg}\textbf{67.75} {\scriptsize(9)} \\
      & Global   & 66.44 {\scriptsize(9)} & 66.65 {\scriptsize(12)} & 66.85 {\scriptsize(12)} & 67.13 {\scriptsize(18)} & 67.59 {\scriptsize(18)} \\
    \bottomrule
  \end{tabular}
\end{table}

\FloatBarrier
\section{Results on the 7.9B MoE Model}
\label{app:small-scale}

We run the same sweep on Ling-3.0-tiny \citep{ling2026tiny} (7.9B MoE) trained over $\{D_1, D_2, D_3\}$ (\Cref{sec:experimental-setup}), evaluating $75$ single checkpoints and $256$ unique merged models ($11{,}585$ benchmark evaluations) across $350\mathrm{B}$--$650\mathrm{B}$ fixed total budgets and $650\mathrm{B}$ per-run merges.
\Cref{tab:small-groups} reports the $650\mathrm{B}$ results in the same format as \Cref{tab:main-results}, and \Cref{tab:small-budget} shows fixed-total scaling.

\begin{table}[ht]
  \centering
  \caption{Main results on the 7.9B MoE model at $650\mathrm{B}$ tokens across the $35$ validation benchmarks (same format as \Cref{tab:main-results}).
    Here $k^\star$ is the selected merge size for each setup (\Cref{sec:method-merging}), $\Delta$ is the gain over the best $650\mathrm{B}$ single-run merge ($D_3$, computed before rounding), and the best score in each column is in bold.}
  \label{tab:small-groups}
  \small
  \renewcommand{\arraystretch}{0.96}
  \setlength{\tabcolsep}{4.8pt}
  \begin{tabular}{llrrrrrr}
    \toprule
    Regime & Method (Runs) & $k^\star$ & PPL & Gen & Math & Avg $\uparrow$ & $\Delta$ \\
    \midrule
    \multirow{3}{*}{Single-Run ($650\mathrm{B}$)}
      & $D_2$ & 12 & 73.77 & 51.76 & 33.44 & 56.27 & $-0.35$ \\
      & $D_1$ & 20 & 73.92 & 51.60 & 33.72 & 56.31 & $-0.31$ \\
      & $D_3$ (baseline) & 20 & 73.87 & 51.79 & 34.96 & 56.62 & $0.00$ \\
    \midrule
    \multirow{4}{*}{\shortstack[l]{\mixmerge\\(Fixed total $650\mathrm{B}$)}}
      & 2-run Balanced ($D_1{+}D_3$) & 16 & 74.20 & 51.84 & 34.43 & 56.66 & $+0.04$ \\
      & \cellcolor{gray!10}2-run Global ($D_1{+}D_3$) & \cellcolor{gray!10}16 & \cellcolor{gray!10}74.15 & \cellcolor{gray!10}51.89 & \cellcolor{gray!10}34.80 & \cellcolor{gray!10}56.74 & \cellcolor{gray!10}$+0.11$ \\
      & 3-run Balanced ($D_1{+}D_2{+}D_3$) & 18 & 73.87 & 51.76 & 34.53 & 56.53 & $-0.10$ \\
      & 3-run Global ($D_1{+}D_2{+}D_3$) & 18 & 73.98 & 51.97 & 34.90 & 56.73 & $+0.11$ \\
    \midrule
    \multirow{6}{*}{\shortstack[l]{\mixmerge\\($650\mathrm{B}$ per run)}}
      & 2-run Balanced ($D_1{+}D_3$) & 16 & 74.29 & 51.60 & 34.38 & 56.59 & $-0.04$ \\
      & 2-run Global ($D_1{+}D_3$) & 16 & 74.01 & 51.73 & \textbf{35.00} & 56.66 & $+0.03$ \\
      & 2-run Balanced ($D_2{+}D_3$) & 16 & 74.44 & \textbf{52.25} & 33.77 & 56.79 & $+0.17$ \\
      & 2-run Global ($D_2{+}D_3$) & 24 & 74.08 & 52.10 & 34.46 & 56.74 & $+0.11$ \\
      & \cellcolor{gtechbg}3-run Balanced ($D_1{+}D_2{+}D_3$) & \cellcolor{gtechbg}42 & \cellcolor{gtechbg}\textbf{74.69} & \cellcolor{gtechbg}51.95 & \cellcolor{gtechbg}34.09 & \cellcolor{gtechbg}\textbf{56.83} & \cellcolor{gtechbg}$\mathbf{+0.20}$ \\
      & 3-run Global ($D_1{+}D_2{+}D_3$) & 30 & 74.38 & 51.84 & 34.73 & 56.79 & $+0.17$ \\
    \bottomrule
  \end{tabular}
\end{table}

\begin{table}[ht]
  \centering
  \caption{Fixed total token budget scaling on the 7.9B MoE model ($350\mathrm{B}$--$650\mathrm{B}$ total tokens, $B/R$ per run).
    Two-run columns report the best pair among $\{D_1, D_2, D_3\}$ at each budget; three-run merges $D_1{+}D_2{+}D_3$.
    The best score in each row is in bold; $\Delta$ is its gain over Single-Run ($D_3$) before rounding.}
  \label{tab:small-budget}
  \small
  \setlength{\tabcolsep}{5.2pt}
  \begin{tabular}{lrrrrrr}
    \toprule
    Total Budget $B$ & Single-Run ($D_3$) & 2-run Bal. & 2-run Glob. & 3-run Bal. & 3-run Glob. & $\Delta$ \\
    \midrule
    $350\mathrm{B}$ & 56.41 & \textbf{56.57} & 56.46 & 56.39 & 56.47 & $+0.16$ \\
    $450\mathrm{B}$ & 56.52 & \textbf{56.69} & 56.54 & 56.39 & 56.41 & $+0.17$ \\
    $550\mathrm{B}$ & 56.59 & \textbf{56.64} & 56.57 & 56.51 & 56.61 & $+0.05$ \\
    $650\mathrm{B}$ & 56.62 & 56.66 & \textbf{56.74} & 56.53 & 56.73 & $+0.11$ \\
    \bottomrule
  \end{tabular}
\end{table}

Compared to 124B, the 7.9B results show three clear limits at small scale:
\begin{itemize}[leftmargin=*, itemsep=1pt, topsep=3pt]
  \item \textbf{Small gains and group trade-offs.}
    The best 7.9B merge ($D_1{+}D_2{+}D_3$, Balanced, $650\mathrm{B}$ per run) gains only $+0.20$ over $D_3$ ($56.62 \to 56.83$, vs.\ $+1.14$ at 124B): PPL rises ($73.87 \to 74.69$) and Gen rises slightly ($51.79 \to 51.95$), but Math drops ($34.96 \to 34.09$), suggesting the much smaller model cannot keep gains across all three groups at once.
  \item \textbf{Weaker runs hurt equal-weight three-run merging.}
    On 7.9B, $D_3$ ($56.62$) is clearly ahead of $D_1$ ($56.31$) and $D_2$ ($56.27$), especially on Math ($34.96$ vs.\ $33.72$ and $33.44$).
    Under fixed total budgets (\Cref{tab:small-budget}), giving equal $1/3$ weight to two weaker, shorter runs pulls 3-run Balanced below $D_3$ ($56.53$ vs.\ $56.62$ at $650\mathrm{B}$), while Global selection ($56.73$) still wins, matching \Cref{sec:analysis-risk} (Global Top-$k$ helps when one run is clearly stronger).
  \item \textbf{Longer runs do not always help when gains are small.}
    With total gains around $0.1$--$0.2$ points, evaluation noise or drift from longer constant learning-rate runs (\Cref{sec:analysis-risk}) can make extra-token gains diminish: for example, $D_1{+}D_3$ at $650\mathrm{B}$ per run ($56.66$ Global, $56.59$ Balanced) sits slightly below fixed-total $650\mathrm{B}$ ($56.74$ Global, $56.66$ Balanced).
\end{itemize}

\section{Results on a Vision-Language MoE Model}
\label{app:vlm}

We also test \mixmerge on Ling-3.0-flash-VL \citep{ling2026flashvl}, a vision-language variant of our 124B MoE model.
On the same 42-layer KDA:MLA (5:1) MoE backbone as Ling-3.0-flash (\Cref{tab:model-specs}), Ling-3.0-flash-VL adds a 27-layer Vision Transformer (ViT) encoder ($1{,}152$ hidden dim., $16$ heads, patch size $16$), a two-layer multi-layer perceptron (MLP) projector, and VideoRoPE, totaling 124B parameters (5.5B activated).

The datasets of two merged runs only differ in a general visual question answering (VQA) subset; we evaluate on $23$ image-text benchmarks covering general VQA, optical character recognition (OCR) and document understanding, chart and table understanding, and visual math (\Cref{app:benchmarks}).
We compare three models: the best single checkpoint, the best Single-Run Merge, and the best two-run \mixmerge combining checkpoints across the two runs.
\Cref{tab:vlm-overview} summarizes the results.

\begin{table}[ht]
  \centering
  \caption{Image-text results on Ling-3.0-flash-VL (124B MoE; equal-weight mean, $0$--$100$ scale; $\Delta$ before rounding).}
  \label{tab:vlm-overview}
  \small
  \setlength{\tabcolsep}{4.5pt}
  \begin{tabular}{lcrrrr}
    \toprule
    Scope & Tasks & Single & Single-Run ($k^\star{=}36$) & Mix ($k^\star{=}48$) & $\Delta$ vs.\ Single-Run \\
    \midrule
    General VQA & 8 & 81.70 & 83.84 & \textbf{84.40} & $+0.55$ \\
    OCR \& Doc & 6 & 85.32 & 86.48 & \textbf{86.79} & $+0.31$ \\
    Chart \& Table & 6 & 74.99 & 76.35 & \textbf{77.39} & $+1.04$ \\
    Visual Math & 3 & 79.56 & 81.84 & \textbf{82.66} & $+0.82$ \\
    \midrule
    Overall & 23 & 80.62 & 82.32 & \cellcolor{gtechbg}\textbf{82.97} & \cellcolor{gtechbg}$\mathbf{+0.65}$ \\
    \bottomrule
  \end{tabular}
\end{table}

Single-run averaging already improves over the single checkpoint by $+1.70$ ($80.62 \to 82.32$), a much larger advantage than on the text-only runs ($+0.54$ in \Cref{tab:main-results}), leaving less room for further gains.
Even on top of that stronger baseline, \mixmerge adds another $+0.65$ ($82.32 \to 82.97$, or $+2.35$ over the single checkpoint).
All four categories improve over single-run averaging, with the largest gains on chart and table tasks ($+1.04$) and visual math ($+0.82$).
Across individual benchmarks, \mixmerge beats single-run averaging on $19/23$ tasks and the single checkpoint on $21/23$ tasks.

\section{Results on a Financial MoE Model}
\label{app:fin}

We also test \mixmerge on a financial variant of our 124B MoE model.
Starting from the same base checkpoint, we train three runs with different proportions of financial data; to check that financial adaptation does not hurt general capabilities, we evaluate them on both $12$ financial benchmarks and the $35$ general benchmarks from \Cref{sec:experiments} ($47$ tasks in total; \Cref{app:benchmarks}).\footnote{These financial MoE experiments use a different evaluation environment from \Cref{sec:experiments}, so absolute scores on the $35$ general benchmarks (PPL, Gen, and Math) in \Cref{tab:fin-overview} are not directly comparable to \Cref{tab:main-results}; all comparisons within \Cref{tab:fin-overview} share the same setup.}
We compare three models: the best single checkpoint, the best Single-Run Merge ($k^\star = 16$) from the same run, and the best three-run \mixmerge (Balanced, $k^\star = 24$, $8$ checkpoints per run) combining checkpoints across the three runs.
\Cref{tab:fin-overview} summarizes the results.

\begin{table}[ht]
  \centering
  \caption{Results on the financial 124B MoE model (equal-weight mean, $0$--$100$ scale; $\Delta$ before rounding).}
  \label{tab:fin-overview}
  \small
  \setlength{\tabcolsep}{4.5pt}
  \begin{tabular}{lcrrrr}
    \toprule
    Scope & Tasks & Single & Single-Run ($k^\star{=}16$) & Mix ($k^\star{=}24$) & $\Delta$ vs.\ Single-Run \\
    \midrule
    Financial & 12 & 76.73 & 77.49 & \textbf{77.94} & $+0.45$ \\
    \midrule
    General & 35 & 63.77 & 66.14 & \textbf{67.33} & $+1.19$ \\
    \quad PPL & 13 & 79.14 & 81.05 & \textbf{81.55} & $+0.50$ \\
    \quad Gen & 15 & 61.74 & 63.07 & \textbf{64.34} & $+1.27$ \\
    \quad Math & 7 & 39.58 & 45.01 & \textbf{47.34} & $+2.33$ \\
    \midrule
    Overall & 47 & 67.08 & 69.04 & \cellcolor{gtechbg}\textbf{70.04} & \cellcolor{gtechbg}$\mathbf{+1.00}$ \\
    \bottomrule
  \end{tabular}
\end{table}

Single-run averaging already improves over the single checkpoint by $+1.96$ overall ($67.08 \to 69.04$), and \mixmerge adds another $+1.00$ ($69.04 \to 70.04$, or $+2.96$ over the single checkpoint).
Compared with single-run averaging, \mixmerge improves both the financial average ($77.49 \to 77.94$, $+0.45$) and the general average ($66.14 \to 67.33$, $+1.19$), with all three general groups going up: PPL by $+0.50$, Gen by $+1.27$, and Math by $+2.33$.

\section{Validation Benchmark Suites}
\label{app:benchmarks}

Each benchmark is evaluated with its standard metric (e.g., accuracy for multiple-choice and math tasks, pass@1 for coding and competition math, and Average Normalized Levenshtein Similarity (ANLS) or relaxed accuracy for OCR and chart tasks) on a higher-is-better $0$--$100$ scale, and averaged within each category and suite:
\begin{itemize}[leftmargin=*]
  \item \textbf{General text suite ($35$ benchmarks; \Cref{tab:benchmarks}).}
    Used in \Cref{sec:experiments}, \Cref{app:small-scale}, and \Cref{app:fin}, covering PPL ($13$ multiple-choice), Gen ($15$ coding, SQL, logic, and question answering (QA) tasks, including EvalPlus \citep{liu2023evalplus} and LiveCodeBench \texttt{2408-2505} \citep{jain2025livecodebench}), and Math ($7$ tasks, including MATH-500 \citep{lightman2024verify}, HMMT Nov.\ 2025, and AIME 2025).
  \item \textbf{Financial suite ($12$ benchmarks; \Cref{tab:fin-benchmarks}).}
    Used in \Cref{app:fin} alongside the general text suite, covering PPL ($4$ financial knowledge and exam tasks), Gen ($6$ financial QA and reasoning tasks), and Mixed ($2$ mixed-mode tasks).
  \item \textbf{Image-text suite ($23$ benchmarks; \Cref{tab:vlm-benchmarks}).}
    Used in \Cref{app:vlm}, covering General VQA ($8$ tasks), OCR \& Doc ($6$ tasks, with OCRBench~v2 averaging its Chinese and English sub-scores into one task), Chart \& Table ($6$ tasks), and Visual Math ($3$ tasks).
\end{itemize}

\begin{table}[H]
  \centering
  \caption{The $35$ general text benchmarks grouped by category.}
  \label{tab:benchmarks}
  \small
  \renewcommand{\arraystretch}{1.04}
  \setlength{\tabcolsep}{6pt}
  \begin{tabular}{p{2.9cm}>{\raggedright\arraybackslash}p{12.1cm}}
    \toprule
    Group & Benchmarks \\
    \midrule
    PPL (13)
      & ARC-c, MMLU, GPQA, CMMLU, C-Eval, MMLU-Pro, CommonsenseQA, PIQA, HellaSwag, C3, RACE-High, CCPM, WinoGrande \\
    \midrule
    Gen (15)
      & LCBench, LCBench-CN, CruxEval, SuperGPQA, BBH, KOR-Bench, AGIEval, HumanEval+, MBPP+, HumanEval-FIM, AutoLogi, ZebraLogic, SQuAD~2.0, BIRD-SQL, LiveCodeBench (2408-2505) \\
    \midrule
    Math (7)
      & OlympiadBench, Omni-Math, TheoremQA, UGMathBench, MATH-500, HMMT Nov.\ 2025, AIME 2025 \\
    \bottomrule
  \end{tabular}
  \vspace{-4pt}
\end{table}

\begin{table}[H]
  \centering
  \caption{The $12$ financial benchmarks used in \Cref{app:fin}, grouped by category.}
  \label{tab:fin-benchmarks}
  \small
  \renewcommand{\arraystretch}{1.04}
  \setlength{\tabcolsep}{6pt}
  \begin{tabular}{p{2.9cm}>{\raggedright\arraybackslash}p{12.1cm}}
    \toprule
    Group & Benchmarks \\
    \midrule
    PPL (4)
      & CFLUE (knowledge), FinanceIQ, FinEval, internal CFA-style exam \\
    \midrule
    Gen (6)
      & BizFinBench (Objective), BizFinBench~v2, Finova, CFinBench, internal CPA-style CFinBench, XFinBench \\
    \midrule
    Mixed (2)
      & OpenFinData, internal CPA-style CFLUE \\
    \bottomrule
  \end{tabular}
  \vspace{-4pt}
\end{table}

\begin{table}[H]
  \centering
  \caption{The $23$ image-text benchmarks used in \Cref{app:vlm}, grouped by category.}
  \label{tab:vlm-benchmarks}
  \small
  \renewcommand{\arraystretch}{1.04}
  \setlength{\tabcolsep}{6pt}
  \begin{tabular}{p{2.9cm}>{\raggedright\arraybackslash}p{12.1cm}}
    \toprule
    Group & Benchmarks \\
    \midrule
    General VQA (8)
      & CountBenchQA (CoT), MMBench~v1.1 (Test), MMBench, MMMU-Pro, HallusionBench, MMStar (CoT), two internal VQA tasks \\
    \midrule
    OCR \& Doc (6)
      & DocVQA, InfoVQA, OCRBench, TextVQA, OCRBench~v2, OmniDocBench~v1.5 \\
    \midrule
    Chart \& Table (6)
      & CharXiv-RQ, ChartQA, TableVQA-Bench, Visual-TableQA, TabMWP-Visual, MMTab \\
    \midrule
    Visual Math (3)
      & MathVerse (Vision-Only), MathVision, MathVista \\
    \bottomrule
  \end{tabular}
  \vspace{-4pt}
\end{table}

\section[Proof of Proposition 5.1]{Proof of \texorpdfstring{\Cref{prop:mix-merge-risk}}{Proposition 5.1}}
\label{app:proof}

\begin{proof}
Since $S_k$ is fixed, $\mathbb{E}_D[\bar{\mathbf{u}}] = 0$ and $\mathbb{E}_{\xi}[\bar{\mathbf{v}} \mid D_1, \ldots, D_R] = 0$.
Hence both the linear term $\nabla L(\bar{\theta})^\top \mathbb{E}_{D,\xi}[\bar{\mathbf{u}} + \bar{\mathbf{v}}]$ and the cross term $\mathbb{E}_{D,\xi}[\bar{\mathbf{u}}^\top H \bar{\mathbf{v}}]$ vanish.
For the mixture term, $\sum_{r=1}^{R} w_r = 1$ and $\operatorname{Cov}_D(\mathbf{u}_r, \mathbf{u}_{r'}) = \rho_D \Sigma_D$ ($r \neq r'$) give
\begin{align}
  \operatorname{Cov}_D(\bar{\mathbf{u}})
  = \sum_{r=1}^{R} w_r^2 \Sigma_D + \sum_{r \neq r'} w_r w_{r'} \rho_D \Sigma_D
  = \left[\rho_D + (1 - \rho_D)\sum_{r=1}^{R} w_r^2\right]\Sigma_D.
\end{align}
For the within-run term, each run $r$ contributes $k_r$ checkpoints with $k_r$ diagonal terms ($\Sigma_{\xi}$) and $k_r(k_r - 1)$ off-diagonal pairs ($\rho_{\xi} \Sigma_{\xi}$).
By conditional independence across runs and $w_r = k_r / k$,
\begin{align}
  \operatorname{Cov}_{D,\xi}(\bar{\mathbf{v}})
  = \frac{1}{k^2}\sum_{r=1}^{R} \big[k_r + k_r(k_r - 1)\rho_{\xi}\big]\Sigma_{\xi}
  = \left[\rho_{\xi} \sum_{r=1}^{R} w_r^2 + \frac{1 - \rho_{\xi}}{k}\right]\Sigma_{\xi}.
\end{align}
Taking expectations of~\Cref{eq:quad-risk} over $D$ and $\xi$ and using $\mathbb{E}[\mathbf{x}^\top H \mathbf{x}] = \operatorname{tr}(H\operatorname{Cov}(\mathbf{x}))$ for zero-mean $\mathbf{x}$ yields~\Cref{eq:mix-merge-risk}.
Since $H, \Sigma_D, \Sigma_{\xi} \succeq 0$, $1 - \rho_D > 0$, and $\rho_{\xi} > 0$, the right-hand side of~\Cref{eq:mix-merge-risk} is non-decreasing in $\sum_{r=1}^{R} w_r^2$.
By Cauchy-Schwarz, $\sum_{r=1}^{R} w_r^2 \ge \frac{1}{R}\big(\sum_{r=1}^{R} w_r\big)^2 = \frac{1}{R}$, with equality if and only if $w_r = 1 / R$ for all $r$, which gives~\Cref{eq:balanced-risk}.
\end{proof}

\end{document}